\pdfoutput=1
\documentclass{article}

\usepackage[preprint]{neurips_2026}

\usepackage[utf8]{inputenc}
\usepackage[T1]{fontenc}
\usepackage{hyperref}
\usepackage{url}
\usepackage{booktabs}
\usepackage{amsfonts,amsmath,amssymb}
\usepackage{microtype}
\usepackage{xcolor}
\usepackage{graphicx}
\usepackage{enumitem}
\usepackage{makecell}
\usepackage{multirow}
\usepackage{ifthen}

\hypersetup{colorlinks=true,linkcolor=blue!50!black,citecolor=blue!50!black,urlcolor=blue!50!black,
  pdftitle={ClockRace on NeuroBench and Event Cameras: Race Levels with Learned Lag Clocks},
  pdfauthor={Tero Keski-Valkama}}

\newcommand{\codeurl}{\url{https://github.com/Hypersleep-ai/clockrace-neurobench}}
\newcommand{\pmsd}[2]{#1\,{\scriptsize$\pm$\,#2}}

\newcommand{\nahead}{three}
\newcommand{\nbenchmarks}{five}
\newcommand{\mgabstract}{On NeuroBench Mackey-Glass forecasting, our ensemble has a mean error (sMAPE) of 11.59 over 30 windows. A Gaussian kernel model reported on 15 December 2026 has lower error in every window, averaging 2.93.}
\newcommand{\mgintro}{has a symmetric mean absolute percentage error (sMAPE) of 11.59, compared with 2.93 for Gaussian kernel regression on the same observations~\citep{neurobench2026pr284}}
\newcommand{\mgverdict}{behind}
\newcommand{\mgclaim}{The Gaussian kernel model has lower reported error in every paired window. The mean gap is 8.66 points. The windows overlap.}

\newcommand{\thuintro}{They recognize 76.53\% of the actions of four unseen people, 2.68 points above CGSSN's 73.85\%, the strongest published result trained on the benchmark's data alone as of 30 November 2026, with every seed triplet above it.}
\newcommand{\thubar}{CGSSN 73.85\\(30 November 2026)}
\newcommand{\thudelta}{$+$2.68}
\newcommand{\thuverdict}{ahead}
\newcommand{\thuclaim}{This is 2.68 points above CGSSN's 73.85\%~\citep{wu2026cgssn}, the strongest published result trained on THU-EACT-50-CHL data alone as of 30 November 2026, with every seed triplet ahead (76.10, 76.29 and 77.21\%); SVG-Mamba's 71.5\%, EventVista's 70.40\% (an ICLR 2027 submission) and HoloEv-Net-Base's 69.85\% follow.}

\newcommand{\dvsabove}{13}
\newcommand{\dvstempabove}{9}
\newcommand{\dvsdate}{11 December 2026}
\newcommand{\dvstopname}{CGSSN}
\newcommand{\dvstop}{99.92}
\newcommand{\dvsdelta}{$-$3.28}
\newcommand{\dvsextrarows}{CGSSN~\citep{wu2026cgssn} & 99.92 & official split \\
EventVista~\citep{anon2026eventvista} & 99.35 & validation-selected; 264 test samples \\
NESTformer~\citep{ancilotto2026nestformer} & 99.30 & 286 of 288 \\
RN-Net~\citep{yoo2023rnnet} & 99.2 & 262 of 264 \\}

\title{ClockRace on NeuroBench and Event Cameras:\\Race Levels with Learned Lag Clocks}

\author{Tero Keski-Valkama\\
  Hypersleep (hypersleep.ai)\\
  \texttt{tero.keski-valkama@hypersleep.ai}}

\begin{document}

\maketitle

\begin{abstract}
Can the same family of models learn new words from five examples each, decode movement from neural spikes and
recognize actions from event cameras? We test ClockRace on three NeuroBench tasks and two event-camera benchmarks.
The models learn which earlier events matter and how far back to look. We train a separate model for each task.
On NeuroBench keyword learning, a frozen network adds 100 spoken keywords from ten previously unseen languages
with five examples per word. Its session-average accuracy over three seeds is 94.18\%, compared with 89.27\%
for the strongest published result (M5) as of 30 November 2026.
On NeuroBench primate reaching, three models trained within each session decode fingertip velocity every 4 ms.
Their six-session test $R^2$ is 0.7139, compared with 0.698 for the strongest causal, validation-selected result
(bigRSNN) as of
30 November 2026. \mgabstract{} On THU-EACT-50-CHL, the model classifies clips of 50 actions by four unseen people with
76.53\% accuracy, compared with 73.85\% for the strongest published result trained on the same data
(CGSSN) as of 30 November 2026. On DVS128 Gesture the same construction, trained separately, achieves
96.64\%, behind \dvsabove{} published results from 96.87\% to \dvstop\%. We report memory use, operation
counts and earlier use of the test sets.
\end{abstract}

\section{Introduction}
\label{sec:intro}

Sensors, nervous systems and machines report the world as events in time: a pixel whose brightness changes, a neuron
that fires, a word that begins. We build models that take events where the input provides them (spikes, level
crossings, the latest events of neighbouring pixels) and race earlier positions at learned lags, so that an input that
does not change adds no input work. This paper reports such models on five public benchmarks:
three tasks of NeuroBench~\citep{yik2025neurobench}, a benchmark suite whose leaderboard scores accuracy together with
footprint and synaptic operations, and two event-camera action benchmarks.

ClockRace~\citep{keskivalkama2026clockrace} names the family. Its common computation is the \emph{race level}
(Section~\ref{sec:race}): every position of a sequence races itself and up to $L$ earlier positions, each candidate at the
rate $\exp(\langle q,k\rangle/\sqrt{d_h} + c_{h,m})$, where $c_{h,m}$ is a learned \emph{lag clock} of head $h$ for lag
$m$, and the position receives the values of the candidates weighted by their normalized rates. A k-winner layer that
keeps a quarter of its units active follows each race level. Each task has its own models, trained on that task's data
alone, with a front end for its kind of input: exponential traces of spike trains, a delay line of a forecast signal,
level crossings of an audio spectrum, and races among the latest events of neighbouring pixels of an event camera
(Section~\ref{sec:models}). No model is shared across tasks.

\begin{table}[t]
\caption{Test results, each from one registered read of the official test data. $\Delta$ is ours minus the strongest
result in the same class as of the date shown (Section~\ref{sec:protocol}). The Mackey-Glass comparison
includes public submissions that learn from samples alone. Arrows give the direction of a better score.}
\label{tab:summary}
\centering
\small
\setlength{\tabcolsep}{4pt}
\begin{tabular}{lllllc}
\toprule
Benchmark & Metric & \makecell[l]{ClockRace\\(ours)} & \makecell[l]{Strongest published\\result (as of)} & $\Delta$ & Verdict \\
\midrule
\makecell[l]{NeuroBench keyword FSCIL\\(MSWC, 100+100 classes)} & \makecell[l]{session-average\\accuracy (\%) $\uparrow$} & \textbf{\pmsd{94.18}{0.27}} & \makecell[l]{M5 ANN 89.27\\(30 November 2026)} & $+$4.91 & ahead \\
\addlinespace
\makecell[l]{NeuroBench primate\\reaching (6 sessions)} & \makecell[l]{test $R^2$ $\uparrow$} & \textbf{0.7139} & \makecell[l]{bigRSNN \pmsd{0.698}{0.002}\\(30 November 2026)} & $+$0.016 & ahead \\
\addlinespace
\makecell[l]{NeuroBench Mackey-Glass\\($\tau=17$, 30 repeats)} & sMAPE $\downarrow$ & \ifthenelse{\equal{\mgverdict}{ahead}}{\textbf{11.59}}{11.59} & \makecell[l]{Kernel ridge 2.93\\(21 December 2026)} & $+$8.66 & \mgverdict \\
\addlinespace
\makecell[l]{THU-EACT-50-CHL\\(50 actions)} & \makecell[l]{top-1 accuracy\\(\%) $\uparrow$} & \ifthenelse{\equal{\thuverdict}{ahead}}{\textbf{76.53}}{76.53} & \makecell[l]{\thubar} & \thudelta & \thuverdict \\
\addlinespace
\makecell[l]{DVS128 Gesture\\(11 gestures)} & \makecell[l]{top-1 accuracy\\(\%) $\uparrow$} & 96.64 & \makecell[l]{\dvstopname{} \dvstop\\(\dvsdate)} & \dvsdelta & behind \\
\bottomrule
\end{tabular}
\end{table}

\paragraph{Results.} Our models lead on \nahead{} of the \nbenchmarks{} benchmarks on the comparison
dates in Table~\ref{tab:summary}.
\begin{itemize}[leftmargin=1.2em,itemsep=1pt,topsep=2pt]
\item \textbf{Keyword few-shot class-incremental learning} (Section~\ref{sec:fscil}). After learning 100 keywords in
five languages, the model adds 100 keywords from ten languages it has never heard, five examples each, by writing one
row of a linear layer per keyword, with no gradient. The session-average accuracy is 94.18\% (seeds 94.18, 94.50, 93.85),
4.91 points above the M5 ANN's 89.27\%, the leaderboard's best entry and the strongest published result as of
30 November 2026. After the last session, with 200 classes, it reads 90.88\%. The 100 base keywords lose 0.32 points over
the ten sessions. The footprint is 2.41\,MB, against M5's 6.03\,MB.
\item \textbf{Primate reaching} (Section~\ref{sec:primate}). The fingertip velocity of a reaching monkey is decoded
causally from motor-cortex spikes every 4\,ms. Three models, each trained on its session's own data, read a six-session
test $R^2$ of 0.7139, ahead of bigRSNN's $0.698 \pm 0.002$, the strongest causal and validation-selected result as of
30 November 2026; bigRSNN pretrains on 40 sessions.
\item \textbf{Mackey-Glass chaotic forecasting} (Section~\ref{sec:mg}). Three models fitted on 750 points each forecast
750 steps from their own predictions; the mean of 48 noisy streams \mgintro{}.
\item \textbf{THU-EACT-50-CHL} (Section~\ref{sec:events}). Races among the latest events of neighbouring pixels give
each event with candidates an edge orientation and, where the candidates are not collinear, a motion direction and a
speed, counted in a sparse memory and read by a spatial and a
temporal readout. \thuintro
\item \textbf{DVS128 Gesture} (Section~\ref{sec:events}). The same construction reads 96.64\%, behind \dvsabove{} published
results between 96.87\% and \dvstop\%.
\end{itemize}

\paragraph{Reading the comparisons.} Each comparison is with the strongest published result on the same data, splits
and protocol, leaving out results shown to select on the test data or to read information the protocol does not give
(Section~\ref{sec:protocol}). Where the bar uses more information than ours (bigRSNN pretrains on 40 sessions) we say
so, and where a stronger number exists outside that class, we name it and state what it uses.
Each comparison was audited before publication: checked by a reviewer who built none of the models. Code: \codeurl.

\section{Related work}
\label{sec:related}

\paragraph{Races and attention.} The normalized rates of independent exponential clocks are the probabilities with which
each clock fires first, the race form of Luce's choice rule~\citep{yellott1977luce}. A race level therefore delivers what
causal softmax attention~\citep{vaswani2017attention} over a bounded window delivers, with a learned additive term per head
and lag in the role of relative-position biases~\citep{raffel2020t5,press2022alibi}. Read as a race, the same weights
are the probabilities of which earlier position fires first (Section~\ref{sec:race}). k-winner layers
follow~\citet{ahmad2019dense}.

\paragraph{Few-shot class-incremental learning.} Nearest-class-mean readouts over a frozen embedding after centring and
L2 normalization (CL2N) are a strong few-shot baseline~\citep{wang2019simpleshot}. Forward-compatible training reserves
embedding room for classes not yet seen by training on virtual classes made by mixing instances of two
classes~\citep{zhou2022fact}. NeuroBench's keyword task~\citep{yik2025neurobench} runs this setting on the Multilingual
Spoken Words Corpus~\citep{mazumder2021mswc}.

\paragraph{Intracortical decoding.} The NeuroBench primate task uses the reaching recordings of
\citet{odoherty2017reaching}. Recurrent spiking networks pretrained across sessions~\citep{liu2024rsnn}, gated recurrent
networks~\citep{wang2024aegru,vasilache2024hybrid} and hybrid spiking networks with non-causal kernels~\citep{krausse2025realtime}
are the published entries.

\paragraph{Event cameras.} Time surfaces decay the times of the latest neighbouring events and cluster
them~\citep{lagorce2017hots}; fitting a plane to the times of neighbouring events gives local visual
flow~\citep{benosman2014flow}. Most recognizers accumulate events into frames or voxels for convolutional, spiking,
transformer or state-space networks~\citep{amir2017gesture,fang2021plif,zheng2021tdbn,zhou2023spikformer,chen2024spikmamba,feng2026svgmamba}.

\section{The race level}
\label{sec:race}

A race level reads a sequence of vectors $x_1, x_2, \dots$ of dimension $d$ and writes a sequence of the same length.
After a layer normalization, linear maps give each position $t$ and head $h$ a query $q_h(t)$, a key $k_h(t)$ and a value
$v_h(t)$ of dimension $d_h = d/H$. Position $t$ races the candidates $t-m$, $m = 0, \dots, L$, that lie within the
sequence, at rates
\begin{equation}
\lambda_h(t,m) = \exp\!\Big(\frac{\langle q_h(t),\, k_h(t-m)\rangle}{\sqrt{d_h}} + c_{h,m}\Big),
\qquad
u_h(t) = \frac{\sum_m \lambda_h(t,m)\, v_h(t-m)}{\sum_m \lambda_h(t,m)},
\label{eq:race}
\end{equation}
where $c_{h,m}$, the lag clock of head $h$ at lag $m$, is a learned table initialized at zero. The outputs $u_h(t)$ of the
heads are mapped back to dimension $d$ and added to $x_t$. Each head's clocks give it its own preference over lags: one
head can read the last few positions and another a span further back.

If each candidate fires after an exponentially distributed delay with rate $\lambda_h(t,m)$, the candidate that fires
first is $t-m$ with probability $\lambda_h(t,m)/\sum_{m'} \lambda_h(t,m')$~\citep{yellott1977luce}, so $u_h(t)$ is the
expected value of the first candidate to fire.

A \emph{k-winner refiner} follows each race level: a layer normalization, a linear map to $2d$ rectified units, of which
only the $k = d/2$ largest activations are kept (a quarter of the units), and a linear map of the kept activations back
to dimension $d$, added to the position's vector. Only the output rows of the winning units are read. Every position
reads only itself and earlier positions, so each output is causal.

\section{Four constructions}
\label{sec:models}

\subsection{Spike trains: primate reaching}
\label{sec:m-primate}

Each 4-ms bin gives every electrode channel $c$ a binary spike indicator $x_c(t)$. Each channel keeps three exponential
traces $\mathrm{tr}_{c,\tau}(t) = \lambda_\tau\,\mathrm{tr}_{c,\tau}(t-1) + (1-\lambda_\tau)\,x_c(t)$ with $\lambda_\tau =
e^{-\Delta/\tau}$ and $\tau = 16$, 64 and 256\,ms, started at the channel's mean over the training data so that a recording
needs no warm-up. The bin's values and traces are standardized and mapped linearly to $d = 96$; the standardization folds
into the encoder's weights and bias, so the bin's own term costs work only for the channels that fired. Four race levels of
four heads ($d_h = 24$) race each bin and the last $L = 64$ bins (256\,ms), each followed by a k-winner refiner (48 of 192
units). Through four levels the receptive field is about one second; the traces carry the longer history. A linear readout
gives the two velocity components at every bin. The model has 337,522 (Indy) or 374,386 (Loco) parameters.

Training minimizes the mean squared error on windows of 512 bins, counted from bin 64 of each window, with AdamW, a
one-cycle schedule to a learning rate of $2\cdot10^{-3}$, weight decay 0.05, dropout 0.1, gradient clipping at norm 1 and
40 passes. A recording is decoded as one causal stream from a fresh state. Three models trained with different seeds are
averaged in velocity.

\subsection{A delay line: autonomous forecasting}
\label{sec:m-mg}

To forecast a signal from its own forecasts, the channels hold the standardized current value and the seven values before
it, shifted as in a delay line, and two traces of the current value at time constants of 4 and 16 steps. A linear map
gives $d = 32$; four race levels of four heads ($d_h = 8$) race each step and the last 24 steps, each followed by a
k-winner refiner (16 of 64 units). The readout gives the next increment divided by the standard deviation of the training
increments, and the forecast is the current value plus that increment. In the autonomous phase the forecast is fed back as
the next value, updating the delay line, the traces and the race buffers. A model has 35,025 parameters.

Each model is fitted on the 750 training points of its window only. Every training step feeds the training
stream with Gaussian input noise of standard deviation 0.003 (standardized units) and the clean next value as the target,
so that the model learns to return perturbed states to the trajectory. At forecast time each model runs 16 streams from the
same start, each feeding back its own previous forecast plus noise of the same size; the forecast is the mean over the 16
streams of each of three models, 48 streams in all. After the predictable phase a chaotic trajectory cannot be followed
point by point; the mean over the streams relaxes towards the attractor's mean instead of drifting out of phase.

\subsection{Level crossings of a spectrum: keyword learning in sessions}
\label{sec:m-kws}

\paragraph{Front end.} Each 1-s clip at 48\,kHz becomes a log-mel spectrogram (1,024-point STFT, Hann window, 10-ms hop,
101 frames, 64 mel bands from 60 to 8,000\,Hz). For every band and frame, the level $r$ above a floor 60\,dB below the
clip's loudest cell gives three channels: $r/60$, and the square roots of the ON and OFF counts of 3-dB steps crossed since
the previous frame. A band whose level does not cross a step emits no event. The channels are standardized with
statistics shared by all bands, over the valid frames: those up to the last frame above the floor or with a crossing.

\paragraph{Network.} Three convolutions of width 5 along the band axis (32 channels, rectified, max pooling by two after
the first two), average pooling to four positions, dropout and a linear map give each frame a vector of $d = 128$. Four race
levels of four heads race each frame and up to 100 earlier frames, each followed by a k-winner refiner (64 of 256 units),
then a final layer normalization. The clip's embedding $e$ is the mean of the final states of its valid frames.

\paragraph{Base training.} The network is trained in a cosine class race: class $j$ scores
$16\,\cos(e - c,\, k_j)$, where $c$ is a running mean of the training embeddings ($c \leftarrow 0.99\,c + 0.01\,\bar{e}$
for each batch), so training uses the centring that the sessions will use. The race also holds \emph{dormant class keys},
one per base class. Each is assigned an ordered pair $(a, b)$ of distinct base classes, and its training examples are
\emph{virtual words}: the first 35--65\% of a clip of class $a$ joined to the last 35--65\% of a clip of class $b$, cut at
$\mathrm{round}(u\,n)$ of each clip's $n$ valid frames for shares $u$ drawn afresh each time. A virtual word has an onset,
a nucleus and an ending taken from real speech but belongs to no base class. Racing the dormant keys against the base keys
teaches the network to keep apart words that share their beginning or their ending, and to place such words away from the
base classes, where new keywords can land. Sixteen virtual words are appended to each batch of 64 clips;
augmentation (time stretch
0.9--1.1, shifts of up to 10 frames and 3 bands, two time masks and two band masks) follows the joining. One cross-entropy
over the base and dormant keys trains the network for 60 epochs (AdamW, learning rate $2\cdot10^{-3}$, weight decay 0.05,
one-cycle schedule with 10\% warm-up, clipping at norm 1).

\paragraph{Sessions.} After base training the network is fixed and the trained class keys, dormant ones included, are
dropped. Each embedding is centred on the mean $m$ of the base training embeddings and normalized,
$z = (e-m)/\lVert e-m\rVert$. From the base training clips the readout computes each base class mean $\mu_j$ and the shared
within-class covariance $S$, shrunk to $S' = 0.9\,S + 0.1\,(\operatorname{tr} S/d)\,I$, and stores $P = S'^{-1}$. Class
$j$ scores $\langle z, P\mu_j\rangle - \tfrac12\,\mu_j^\top P \mu_j$, which ranks classes as the nearest class mean under
the shared covariance does; the keys $P\mu_j$ and biases form one linear layer. A new keyword gets the mean of $z$ over its
five examples and writes its key and bias into a zero row. Nothing else changes and no gradient is computed; rows of
classes not yet seen are masked.

\subsection{Races among neighbouring pixels: event cameras}
\label{sec:m-events}

\paragraph{Races.} Every pixel keeps the time of its latest event of each polarity. When an event arrives at pixel
$(x, y)$ at time $t_e$, the neighbouring pixels at Chebyshev distance 1 to 2 (24 pixels) offer their latest same-polarity
times $t_q$, and those with a lag $\ell = t_e - t_q$ within 50\,ms are its candidates. Lags are exact differences of the
microsecond time stamps; no time is rounded to a frame. The race is evaluated before the event's own time is written.
\begin{itemize}[leftmargin=1.2em,itemsep=1pt,topsep=2pt]
\item The \emph{winner}, the candidate of smallest lag, is the neighbour that fired last. A moving edge passes the pixels
along it within microseconds and the next pixel across it only after it has moved, so the winner lies along the edge: its
offset gives the edge orientation (four bins).
\item A least-squares plane $\tau = a\,d_x + b\,d_y$ through the event, fitted to the candidates' times $\tau = -\ell$
over their offsets $(d_x, d_y)$, gives the motion direction $\operatorname{atan2}(b, a)$ (eight bins) and the inverse
speed $\sqrt{a^2+b^2}$. It is fitted for events with at least three candidates whose offsets are not collinear
(the determinant of the offset sums exceeds one half). A speed band splits fast from slow at the median inverse speed of
the training recordings: 3,500\,µs per pixel on the $128 \times 128$ sensor and 6,300 on the $346 \times 260$ sensor.
\end{itemize}
An event without a candidate within the window, such as an isolated noise event, has no race.

\paragraph{Sparse counters.} Each event increments at most three counters: a motion counter addressed by its 16-pixel
spatial cell, motion direction, polarity and speed band; an orientation counter (cell, orientation, polarity); and an
occupancy counter (cell, polarity). A counter that no event addresses costs nothing. A region transition table records
how motion changes: for each $32 \times 32$-pixel region and 30-ms window, the dominant direction is the most frequent one
when at least eight events voted, and each pair of consecutive dominant directions increments one of $8 \times 8$ entries
of the region's table. Counters enter the readouts as square-root fractions of the recording's events, and transition tables as
square-root fractions of the recording's transitions. On the
$346 \times 260$ sensor the cells lie on a $352 \times 288$ array padded equally on both sides, so that a horizontal mirror
maps cells onto cells.

\paragraph{Spatial readout.} The counters, as maps over the cells (one channel per address, and one per transition-table
entry with the value of the cell's region), are standardized and read by two $3\times3$ convolutions of 64 channels,
average pooling to $4\times4$, dropout and a linear map to class scores. It is trained on the training recordings and their
mirrors, with mirrored classes (a left-hand wave to a right-hand wave).

\paragraph{Temporal readout.} The same races, counted per 100-ms window into 21 maps per cell (eight directions times two
speed bands, four orientations, occupancy), are read in time order. A shared encoder (two $3\times3$ convolutions of 32
channels, pooling to $4\times4$, a linear map to $d = 96$) feeds four race levels of four heads; every window races itself
and every earlier window of the recording, with lag clocks to 64 windows and later lags sharing the last clock, and
k-winner refiners keep 48 of 192 units. Each window gets class probabilities; the recording's are their normalized
geometric mean. Every window is trained on the recording's class (AdamW, one-cycle to $2\cdot10^{-3}$, weight decay 0.05,
dropout 0.1; 40 passes on DVS128 Gesture, 30 on THU-EACT-50-CHL). Because each window races only itself and earlier
windows, the class can be read while the motion is under way.

\paragraph{Placement copies and averaging.} People stand in different places, appear at different sizes and move for
different times. Copies of each training recording are shifted, scaled about the mean event position and cropped, with ranges set
to the measured spread of the training people: on DVS128 Gesture six copies, shifted by up to 16 pixels vertically and 6
horizontally and cropped to at least 80\% of the duration; on THU-EACT-50-CHL shifts up to 50 pixels horizontally and 44
vertically and scale factors up to 1.27. The races of every
copy are recomputed from its moved events. Three spatial and three temporal readouts trained with different seeds are
averaged within each kind, and the two averages with equal weights; no weight is fitted.

\section{Protocols and test reads}
\label{sec:protocol}

Every score is NeuroBench's or the benchmark's own metric on the official test data, computed from one registered read:
the configuration, seeds and statistic were written down and committed before the test data were scored, and selection
used training or validation data only. Where an earlier read of the same test data exists, we state it.
\begin{itemize}[leftmargin=1.2em,itemsep=1pt,topsep=2pt]
\item \textbf{Keyword FSCIL.} NeuroBench's MSWC subset (CC BY 4.0) and harness (version 2.3.0, unmodified; version 2.4.0
changes neither the task's loaders nor its metrics). The configuration was chosen on pseudo-incremental sessions over
held-out base languages (60 base classes, four sessions of ten), with no official test material. The official read was the
first and only one. Clips were decoded with ffmpeg's libopus decoder instead of the loader's torchaudio backend (largest
waveform difference $6.1\cdot10^{-4}$; the same decisions on 100 of 100 checked clips); our session sampler is seeded and
draws from the upstream sampler's distribution.
\item \textbf{Primate reaching.} The official loader with the leaderboard settings (4-ms bins, train ratio 0.5, no delay).
Each session's models were fitted on its first 75\% of reaches (training and validation blocks) and selected on the
validation blocks. The test blocks were streamed once from a fresh state and scored with the official $R^2$ class. This is
the second read of the test blocks: in October 2026 a different, smaller model of ours read every session's test block
once, and its development session (\texttt{indy\_20170131\_02}) ten more times.
\item \textbf{Mackey-Glass.} The official \texttt{mg\_17.npy} series and protocol: 30 repeats at offsets of 0 to 14.5
Lyapunov times, 750 teacher-forced training points, the first test input read, then 749 steps fed with the model's own
predictions, scored with the official sMAPE class. The configuration was chosen on the $\tau=18$ and $\tau=19$ series
only. This is our second read of the $\tau=17$ protocol: an October 2026 model read it first (14.84). The decision to read
came from a registered rule that projected the development score through that October result ($13.98 \times 14.84 / 20.09
= 10.33$ against a threshold of 12.3).
\item \textbf{THU-EACT-50-CHL.} The official subject-disjoint split~\citep{gao2023thueact}: 1,786 training clips of 14
subjects and 544 test clips of 4 others, 46 of the 50 classes present in the test. Selection by seven-fold cross-validation
over whole training subjects; one fit on all 14 subjects; scored on all 50 trained classes. The read was the first and only
use of the test clips.
\item \textbf{DVS128 Gesture.} The official 11-class split~\citep{amir2017gesture}: 23 training users, 288 test gestures of
6 others. Selection by five-fold cross-validation over whole training users. The reported read is the second registered
read of this construction (the first, of an earlier configuration, read 94.44\%, and the work between the two reads
started from its per-class errors); five runs of a different model had
scored the test users before.
\end{itemize}
Each score with three seeds is the mean of three independently trained models; on the event cameras each of the three is a
seed triplet's average of three spatial and three temporal readouts.

Footprint and synaptic operations of the three NeuroBench tasks come from NeuroBench's own harness (version 2.3.0,
vendored unmodified; its metric, model and benchmark files equal those of release 2.4.0), run on the registered models: in
the keyword read itself, and for primate reaching and Mackey-Glass in a registered pass after the reads, which reproduced
every session's $R^2$ exactly and every repeat's sMAPE within $10^{-12}$. The harness imports a spiking-network library
only for type checks and state resets, which none of our models use; a stub defining those names stood in for it. The
harness counts operations only in its connection layers (linear, convolution and recurrent), per test sample, so the race
arithmetic, the k-winner selection and the stream noise fall outside its count; wherever we print a harness count, our own
count under NeuroBench's definitions stands beside it.

\section{Results}
\label{sec:results}

\subsection{Keyword few-shot class-incremental learning}
\label{sec:fscil}

\begin{table}[t]
\caption{NeuroBench keyword FSCIL in the leaderboard's columns. Ours: three seeds, resource metrics from the NeuroBench
harness on session 0 at batch size 1 (mean over seeds). Accuracy: the 100 base classes at session 0 (ours and SNN-CL2N
with their session readouts, M5 and SNN with their trained readouts, as the leaderboard prints), and the average over
sessions 0--10. Synaptic operations are per model execution: one per 1-s clip for ours and M5, one per time
step for the spiking rows (execution rate 200). The harness counts Linear and convolution layers; the race arithmetic inside the race levels (3.56M multiply-adds per
clip, counted by our code) is not such a layer and is printed beside the harness's effective MACs.}
\label{tab:fscil}
\centering
\footnotesize
\setlength{\tabcolsep}{2.6pt}
\begin{tabular}{lccccccc}
\toprule
Entry & \makecell{Base / session\\average (\%)} & \makecell{Footprint\\(bytes)} & \makecell{Exec.\\rate} & \makecell{Conn./act.\\sparsity} & Dense & \makecell{Eff.\\MACs} & \makecell{Eff.\\ACs} \\
\midrule
\textbf{ClockRace (ours)} & 98.61 / \textbf{94.18} & \textbf{2.41E6} & 1 & 0.022 / 0.780 & 6.65E7 & \makecell{4.27E7\\+ 3.56E6 race} & 0 \\
M5 ANN~\citep{yik2025neurobench} & 97.09 / 89.27 & 6.03E6 & 1 & 0.0 / 0.783 & 2.59E7 & 7.85E6 & 0 \\
SNN-CL2N~\citep{neurobench2026pr279} & 93.48 / 86.93 & 1.36E7 & 200 & 0.049 / 0.900 & 3.37E6 & 0 & 3.39E5 \\
SNN~\citep{yik2025neurobench} & 93.48 / 75.27 & 1.36E7 & 200 & 0.0 / 0.916 & 3.39E6 & 0 & 3.65E5 \\
\bottomrule
\end{tabular}
\end{table}

\begin{figure}[t]
\centering
\includegraphics[width=0.62\linewidth]{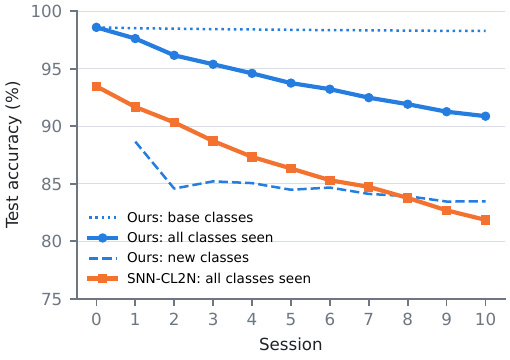}
\caption{Keyword FSCIL: test accuracy after each session, mean of three seeds. Session 0 scores the 100 base classes;
each later session adds ten keywords of one new language and scores every class seen so far. SNN-CL2N's per-session values
are as printed in its leaderboard submission; M5 prints only its session average.}
\label{fig:fscil}
\end{figure}

On the official protocol the model's session-average accuracy is $94.18\%$ (seeds 94.18, 94.50 and 93.85; population
standard deviation 0.27), against 89.27\% for the M5 ANN, the leaderboard's best entry and the strongest published result
on this protocol as of 30 November 2026, 86.93\% for SNN-CL2N and 75.27\% for the SNN baseline (Table~\ref{tab:fscil}).
After the tenth session, with 200 classes and 20,000 test clips, it reads 90.88\%, against SNN-CL2N's 81.86\% and about
85.0\% for M5 (read from the NeuroBench paper's figure). Figure~\ref{fig:fscil} shows the curve. The 100 base keywords
fall from 98.61\% to 98.29\% while 100 new keywords join; new-keyword accuracy averaged over the sessions is 84.80\%
(M5: 79.61\%). By language, the final-session accuracy of the new keywords ranges from 74.6\% (Spanish) to 89.2\%
(Esperanto). One hundred further draws of the session order and examples per seed give a session average of 94.23\%.

\paragraph{What the parts add.} On the development protocol (held-out base languages, 40 paired repeats with identical
draws), the cosine class race adds 1.95 points of session-average accuracy over a race of linear class scores on every
frame; the shared covariance adds 0.50 over centred and normalized class means without it; and the 60 dormant class keys
of that protocol add 0.85 points of session average and raise the new keywords' final-session accuracy from 77.95\% to
81.70\%, with session-0 accuracy unchanged (98.64\% against 98.68\%). Each holds in 40 of 40 paired repeats.

\paragraph{Cost.} The model holds 2.5 times less state than M5 and 5.6 times less than the spiking rows, and runs 5.4
times M5's effective multiply-adds per clip in the harness's count, plus 3.56 million multiply-adds of race arithmetic
that the harness does not count. Our own count of the network's work (the encoder, the race levels with only the winning
output rows of each refiner, and the races over earlier frames) is 62.9 million multiply-adds per clip on the development
clips. Its multiply-adds run once per 1-s clip over about 83 valid 10-ms frames; a
clip has on average 5,028 ON and OFF events and 3,190 of its 5,280 valid band-frame cells above the floor.

\subsection{Primate reaching}
\label{sec:primate}

\begin{table}[t]
\caption{NeuroBench primate reaching: test $R^2$ per session (official $R^2$ class; each test block streamed once). Ours:
the registered ensemble of three models, each trained on its own session only. bigRSNN: five-seed mean, pretrained on 40
sessions. AEGRU: five runs, with an input window chosen on test $R^2$. Sessions: \texttt{indy\_20160622\_01}, \texttt{indy\_20160630\_01},
\texttt{indy\_20170131\_02}, \texttt{loco\_20170210\_03}, \texttt{loco\_20170215\_02}, \texttt{loco\_20170301\_05}. Footprint in
bytes; operations per 4-ms bin. Ours: footprint and effective MACs from the NeuroBench harness, and beside them our own
count under NeuroBench's definitions with the race arithmetic; others as printed.}
\label{tab:primate}
\centering
\footnotesize
\setlength{\tabcolsep}{3pt}
\begin{tabular}{lcccccccc}
\toprule
Entry & \makecell{Indy\\0622} & \makecell{Indy\\0630} & \makecell{Indy\\0131} & \makecell{Loco\\0210} & \makecell{Loco\\0215} & \makecell{Loco\\0301} & Mean & \makecell{Footprint;\\operations} \\
\midrule
\textbf{ClockRace (ours)} & \textbf{0.825} & \textbf{0.668} & \textbf{0.775} & 0.685 & 0.571 & \textbf{0.759} & \textbf{0.7139} & \makecell{4.06--4.51E6;\\harness 908k eff.\ MACs;\\own 843k MACs + 159k race} \\
bigRSNN~\citep{liu2024rsnn} & 0.770 & 0.585 & 0.772 & \textbf{0.698} & \textbf{0.629} & 0.734 & 0.698 & 4.83E6; 42,004 ACs \\
AEGRU~\citep{wang2024aegru} & 0.76 & 0.65 & 0.76 & 0.68 & 0.62 & 0.70 & 0.70 & 45,520; 25,316 MACs \\
tinyRSNN~\citep{liu2024rsnn} & 0.752 & 0.545 & 0.746 & 0.622 & 0.608 & 0.690 & 0.660 & 27,144; 304 ACs \\
\bottomrule
\end{tabular}
\end{table}

\begin{figure}[t]
\centering
\includegraphics[width=0.6\linewidth]{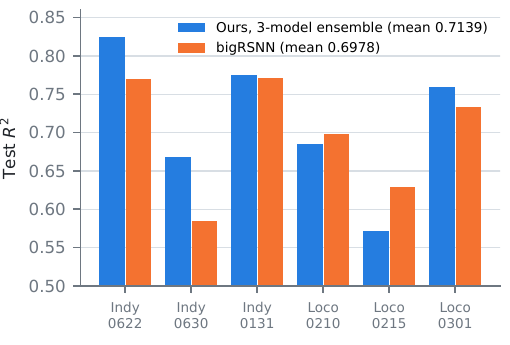}
\caption{Primate reaching: test $R^2$ per session for the registered three-model ensemble and for bigRSNN.}
\label{fig:primate}
\end{figure}

The registered ensemble reads a six-session test $R^2$ of 0.7139 (Table~\ref{tab:primate}, Figure~\ref{fig:primate}),
ahead of bigRSNN's $0.698 \pm 0.002$, the strongest causal and validation-selected result as of 30 November 2026, and ahead
on four of six sessions. Per monkey it reads 0.756 (Indy) and 0.672 (Loco), against bigRSNN's 0.709 and 0.687. Without
the session that our October model read repeatedly (\texttt{indy\_20170131\_02}), the five-session mean is 0.7016 against
bigRSNN's 0.6831.

\paragraph{The comparison.} bigRSNN~\citep{liu2024rsnn} pretrains each monkey's network on the first 75\% of 30 (Indy) or
10 (Loco) sessions and fine-tunes it per session; our models train on each session's own first 75\% of reaches. The
single models average 0.6932, below bigRSNN's 0.6978 per seed; the registered statistic, written before the read, is the
three-model ensemble, and its cost counts all three. Three results print higher numbers and use more information:
AEGRU's leaderboard row of 0.71 chose its input window from a heat map of $R^2$ on the test sets~\citep{wang2024aegru}
(its organizer-verified score, with the same window, is 0.6982); a GRU decoder at 0.707 reads windows of 4.096\,s with
interpolation~\citep{vasilache2024hybrid}; and BMnet at 0.717 uses centred kernels that read about 1.3\,s of later
spikes~\citep{krausse2025realtime}.

\paragraph{What the race levels add.} On the validation blocks, the race levels over the traces add 0.305 to the
six-session $R^2$ of the three-model ensemble over the same traces read by a linear map; the traces alone are a weak decoder.

\paragraph{A cheaper model, read later and not counted.} After this result we registered a third read of the test blocks
for one model pretrained, per monkey, on that monkey's sessions (30 for Indy, 10 for Loco, the benchmark sessions'
training parts among them) with a learned vector per session, whose race levels
run every eighth bin over the last 16 update bins while a skip path from the current bin feeds the readout, and whose
encoder updates only for the channels that fire. Fine-tuned per session, one such model reads a six-session test $R^2$
of 0.7161 (seeds 0.7127, 0.7178 and 0.7176) at 35,647 operations per bin (32,088 multiply-accumulates and 3,559
accumulates; bigRSNN: 42,004 accumulates) and 1.50\,MB, counted by our code under NeuroBench's definitions; three
averaged read 0.7334. It uses recording data beyond each
session, as bigRSNN does, and is reported as a later read.

\paragraph{Cost.} In NeuroBench's harness the counted ensemble has a footprint of 4.06\,MB (Indy) and 4.51\,MB (Loco),
against bigRSNN's 4.83\,MB, an activation sparsity of 0.753 and 907,832 effective multiply-adds per bin (dense 1,082,799).
The harness counts the linear layers per test bin, including the 256 bins of context recomputed at each boundary of the
8,192-bin chunks in which a test block is streamed. Our own count under NeuroBench's definitions, without that
recomputation, is 843,391 effective multiply-adds in the linear layers, where the bin's own input term charges only
channels that fired, plus 159,120 multiply-adds of race arithmetic that the harness does not count: 1,019,071 operations
per bin in all with the trace updates, normalization and selection.

\subsection{Mackey-Glass chaotic forecasting}
\label{sec:mg}

\begin{figure}[t]
\centering
\includegraphics[width=\linewidth]{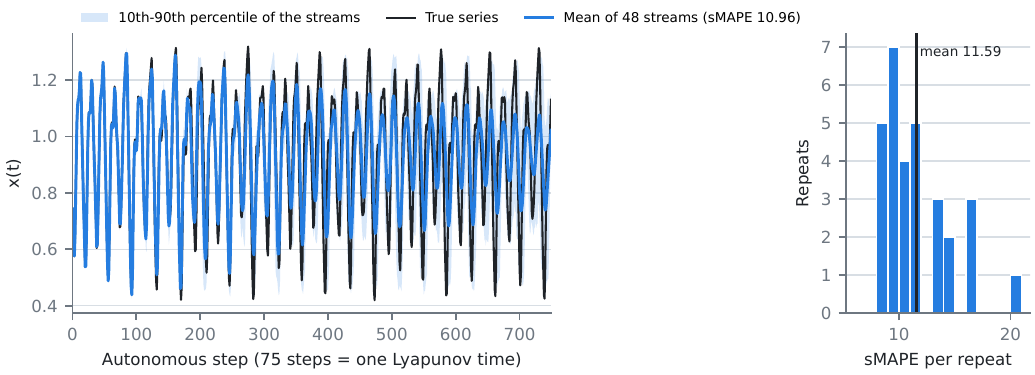}
\caption{Mackey-Glass ($\tau=17$): left, the repeat with the median sMAPE, the true series and the mean of the 48
autonomous streams over the 750 forecast steps; right, the sMAPE of all 30 repeats.}
\label{fig:mg}
\end{figure}

\begin{table}[t]
\caption{Mackey-Glass ($\tau=17$), 30-repeat sMAPE (lower is better), with what each result uses. Work per predicted point
and memory use as reported. Our count includes the race arithmetic and stream state. We give harness figures in the
text. Kernel memory is the mean registered footprint in float64.}
\label{tab:mg}
\centering
\footnotesize
\setlength{\tabcolsep}{3pt}
\begin{tabular}{p{3.6cm}rp{5.0cm}p{3.3cm}}
\toprule
Result & sMAPE & What it uses & Work; footprint \\
\midrule
ClockRace (ours), 3 models $\times$ 16 streams & 11.59 & 750 points per window; configuration chosen on $\tau=18, 19$ & 1.29M MACs + 0.31M race; 1.60\,MB \\
ClockRace (ours), 3 models $\times$ 1 stream & 13.08 & same models, no stream noise & 100k MACs with the race; 0.49\,MB \\
Kernel ridge~\citep{neurobench2026pr284} & 2.93 & two validation folds within each training window & 67,534 bytes \\
(64, 64) MLP~\citep{katti2026ferronds} & 14.14 & 64-sample context; validation-selected & 8,385 parameters \\
LSTM, leaderboard~\citep{yik2025neurobench} & 13.37 & hyperparameters swept on the 30 evaluation series & 60.3k MACs; 0.49\,MB \\
ESN, leaderboard~\citep{yik2025neurobench} & 14.79 & hyperparameters chosen on the 30 evaluation series & 4.37k MACs; 0.28\,MB \\
GLE~\citep{ellenberger2026gle} & 14.25 & series resampled at 985 steps per Lyapunov time & -- \\
Issue~278~\citep{neurobench2026issue278} & 4.61 & a score stated without method, code or per-repeat values & -- \\
Pull request 283~\citep{neurobench2026pr283} & 0.0215 & a model fitted to the generating equation's own parameters (9 December 2026) & 1,160 bytes \\
\bottomrule
\end{tabular}
\end{table}

Three models, each fitted on the 750 training points of its window and running 16 noisy streams, read a 30-repeat sMAPE
of 11.59 (official class: 11.586; Figure~\ref{fig:mg}). Per repeat the score ranges from 8.14 to 20.47. Over the three
thirds of the horizon it reads 3.6, 13.1 and 18.0: the forecast tracks the trajectory for a median of 83 steps, about
1.1 Lyapunov times, and then holds the attractor's shape without its phase. A single model with its 16 streams reads 11.65,
12.36 and 12.28 for the three seeds; the same three models with one noiseless stream each read 13.08, at 494,172 bytes.
\mgclaim

\paragraph{Published and stated results.} Table~\ref{tab:mg} lists them with what each uses. The leaderboard's LSTM
(13.37) and ESN (14.79) took their hyperparameters from sweeps on the 30 evaluation series of $\tau=17$, as the NeuroBench
paper states in its methods~\citep{yik2025neurobench}; a validation-selected (64, 64) multilayer perceptron reads
14.14~\citep{katti2026ferronds}; GLE's 14.25 is scored on series resampled at 985 steps per Lyapunov
time~\citep{ellenberger2026gle}. In the NeuroBench repository, an issue opened on 20 September 2026 states a score of 4.61 without method, code or
per-repeat values, so it cannot be checked~\citep{neurobench2026issue278}.

Two open NeuroBench submissions report lower errors. On 15 December 2026, \citet{neurobench2026pr284} reported
2.93 using Gaussian kernel ridge regression to predict successive changes. Each fit selects the history length,
width and penalty on two chronological folds within its 750 training pairs, then forecasts autonomously.
The author reports earlier screening of other model families on these public windows. The submission of
9 December~\citep{neurobench2026pr283} reports 0.0215 using the form of the generating equation and fitting its
five parameters. We report that result separately because the other models receive only samples. The author
also reports earlier exploration on these windows. Neither submission had been merged as of 21 December 2026.

\paragraph{What carries the score.} On the $\tau=17$ models' training streams, the race levels spread their firing almost
evenly over lags 0 to 24 (0.038--0.043 of the mass per lag) and the lag clocks stayed near zero: the delayed state
$x(t-17)$, 6.5 steps back at this sampling, enters through the delay line, and the races act as a window average feeding
the refiners. The noisy streams carry the rest: their mean reads 11.59 against 13.08 for one noiseless stream per model.

\paragraph{Cost.} In NeuroBench's harness the counted model has a footprint of 420,324 bytes, the parameters and buffers of
the three models, an activation sparsity of 0.753 and 1,292,070 effective multiply-adds per predicted point (dense 1,587,640). Our own
count under NeuroBench's definitions is 1,294,848 effective multiply-adds in the linear layers plus 307,200 multiply-adds
of race arithmetic that the harness does not count (48 streams of 26,976 and 6,400): 1,741,296 operations in all with the
softmax, normalization and selection, with a footprint of 1.60\,MB once the state of the 48 streams is included. Neither
count includes the teacher-forced pass over the 750 training points that warms each stream; the official LSTM's warm-up
also runs before the harness and goes uncounted. The LSTM costs 60,300 multiply-adds and 0.49\,MB.

\subsection{Event cameras: THU-EACT-50-CHL and DVS128 Gesture}
\label{sec:events}

\begin{table}[t]
\caption{THU-EACT-50-CHL, official-test top-1 accuracy (\%), 544 clips of four unseen subjects. CHL: trained on the
benchmark's training subjects alone. Ours: mean over three seed triplets. Below the line, results not compared, with the
reason in their columns; AGFI-Net's value is read from the results figure of the repository its paper names as its code.}
\label{tab:thu}
\centering
\footnotesize
\setlength{\tabcolsep}{3pt}
\begin{tabular}{lrp{3.9cm}p{3.6cm}}
\toprule
Result & Top-1 & Training data & Selection \\
\midrule
\textbf{ClockRace (ours), both readouts} & \textbf{76.53} & CHL only & cross-validation over training subjects \\
\quad spatial readouts alone (ours) & 71.88 & CHL only & reported component \\
\quad temporal readouts alone (ours) & 68.20 & CHL only & reported component \\
CGSSN~\citep{wu2026cgssn} & 73.85 & event clips; projected joint positions of unstated source & fixed 200 epochs; no validation set described \\
SVG-Mamba~\citep{feng2026svgmamba} & 71.5 & CHL only & not stated \\
EventVista~\citep{anon2026eventvista} & 70.40 & CHL only; ICLR 2027 submission & validation; three runs 70.28 $\pm$ 0.21 \\
HoloEv-Net-Base~\citep{hao2026holoev} & 69.85 & CHL only & not stated \\
CSTR ViT-Base~\citep{norrby2026cstr} & 68.6 & CHL only & validation split \\
SMV-EAR~\citep{fan2026smvear} & 66.7 & CHL only & not stated \\
EV-ACT~\citep{gao2023thueact} & 58.5 & CHL + ImageNet-pretrained backbone & not stated \\
\midrule
CSTR ViT-Tiny~\citep{norrby2026cstr} & 78.7 & CHL + DailyDVS-200 pretraining & validation split \\
AGFI-Net~\citep{feng2026agfinet} & 78.3 & CHL; trained from scratch (released code) & released training script for classification: no validation set, best test epoch recorded (\texttt{run\_rec-det.py} L113--119, L152--157) \\
\bottomrule
\end{tabular}
\end{table}

\paragraph{THU-EACT-50-CHL.} Eighteen people perform 50 everyday actions in front of a $346 \times 260$ event camera from
four directions~\citep{gao2023thueact}. The model reads 76.53\% (seed triplets 76.10, 76.29 and 77.21\%; 414, 415 and 420
of 544 clips; Table~\ref{tab:thu}). \thuclaim{} Table~\ref{tab:thu} lists the published results with what each uses and how each was
selected. CGSSN reads 73.85\% on the official test split, trained for a fixed 200 epochs with no
validation set described~\citep{wu2026cgssn}; it maps the events onto 25 regions centred on projected skeleton joint
positions, which the benchmark's release does not contain and the paper does not say how it obtains. SVG-Mamba reads
71.5\%, trained from scratch with its selection not stated~\citep{feng2026svgmamba}. AGFI-Net reports 78.3\% in the
results figure of the repository its paper names as its code~\citep{feng2026agfinet}; that repository's training script,
for classification, builds no validation set and records the best test accuracy over the training epochs
(\texttt{run\_rec-det.py}, lines 113--119 and 152--157, commit 474fa0d). The
spatial readouts alone read 71.88\% and the temporal readouts alone 68.20\%; their average is better than either, as in
cross-validation. By test subject the accuracy ranges from 80.0--83.0\% (subjects 22 and 23) to 66.9--69.1\% (subject 25).
The six readouts hold 1.56M parameters, against HoloEv-Net-Base's 12.5M (SVG-Mamba prints no parameter count for this
dataset). Pretraining on the 47 subjects of DailyDVS-200 lifts CSTR ViT-Tiny to 78.7\%; that uses external data, and our
models use none. The most frequent errors fall on small hand and head movements such as rubbing hands, calling with a phone and
saluting.

\begin{table}[t]
\caption{DVS128 Gesture, official 11-class test accuracy (\%), six unseen users. The official test set holds 288
samples when the forward and backward arm rolls are cut apart and 264 when they are not; notes give the count where a
result states it. Above ours: every
published result whose selection is not shown to use the test data. Below ours: three published results under
96.64\%, PLIF and the rollout ANN, both validation-selected, and the dataset's own system.}
\label{tab:dvs}
\centering
\small
\setlength{\tabcolsep}{4pt}
\begin{tabular}{lrl}
\toprule
Result & Accuracy & Note \\
\midrule
\dvsextrarows
SpikMamba~\citep{chen2024spikmamba} & 99.01 & \\
STSC-SNN~\citep{yu2022stsc} & 98.96 & \\
STAA-SNN~\citep{zhang2025staa} & 98.61 & mean $\pm$ 0.20 \\
Spikformer~\citep{zhou2023spikformer} & 98.3 & \\
SVG-Mamba~\citep{feng2026svgmamba} & 98.3 & \\
PfA-SNN~\citep{sun2025pfasnn} & 97.73 & \\
REACT~\citep{keime2026react} & 97.6 & mean $\pm$ 0.3, three seeds \\
LIAF-Net~\citep{wu2020liafnet} & 97.56 & \\
tdBN~\citep{zheng2021tdbn} & 96.87 & 279 of 288 \\
\midrule
\textbf{ClockRace (ours), both readouts} & \textbf{96.64} & mean of three seed triplets \\
\quad temporal readouts alone (ours) & 98.03 & reported component \\
\quad spatial readouts alone (ours) & 95.37 & reported component \\
\midrule
PLIF, validation-selected~\citep{fang2021plif} & 96.53 & 278 of 288 \\
Rollout ANN~\citep{kugele2020efficient} & 95.68 & validation-selected, ten trials \\
TrueNorth CNN~\citep{amir2017gesture} & 94.59 & the dataset's own system \\
\bottomrule
\end{tabular}
\end{table}

\paragraph{DVS128 Gesture.} Twenty-nine people perform 11 hand and arm gestures in front of a $128 \times 128$ event
camera~\citep{amir2017gesture}. The registered average of spatial and temporal readouts reads 96.64\% (triplets 96.88,
95.83 and 97.22\%), behind \dvsabove{} published results from tdBN's 96.87\%~\citep{zheng2021tdbn} to \dvstopname's
\dvstop\% (Table~\ref{tab:dvs}) and above PLIF's validation-selected 96.53\%~\citep{fang2021plif}.
Results whose code or text shows a checkpoint chosen on the test data, which reach 97.57--99.3\%, are not listed;
ExACT's 98.86\%~\citep{zhou2024exact} uses CLIP-pretrained encoders, a separate class. The
temporal readouts alone, reported in the same read and not selected from, read 98.03\%, also behind \dvstempabove{} of the \dvsabove.
In cross-validation over the training users the average led the temporal readouts (97.70\% against 96.77\%); on the test
users the order reversed, and the errors the average keeps are the spatial readouts' (air guitar read as ``other'', and
air drums against hand clap). Read from the opening of each test gesture, the temporal readouts recognize 92.0--93.8\% of
the gestures after 0.25\,s and 96.9--98.3\% after 1\,s.

\paragraph{Cost.} A DVS128 test gesture (6.8\,s on average) has 410,000 events; its races take 9.85 million register
reads, 376,000 races with a winner, 339,000 plane fits and 1.13 million counter increments, and the six readouts take 285
million multiply-adds, a dense count that includes empty cells. A THU-EACT-50-CHL test clip has 74,900 events, 1.80 million
register reads and 199,600 counter increments, and its six readouts take 688 million multiply-adds.

\section{Discussion}
\label{sec:discussion}

The four constructions share one computation and differ in what feeds it. In each, the race levels read how the input evolves
over earlier positions, the k-winner refiners keep a quarter of their units active, and the front ends do input work where the
input changes: spikes that fire, bands that cross a level step (beside a level channel that keeps the steady spectrum),
pixels whose neighbours fired within the window. The
measurements show where each part pays. On primate reaching the race levels over the traces add 0.305 $R^2$ for the
three-model ensemble over the same traces read linearly. On keywords, capacity trained on words that do not exist, the dormant class keys, raises the
accuracy of words that arrive later, while the network and the earlier keys stay untouched. On event cameras, exact
microsecond lags between neighbouring pixels give each event with candidates an edge orientation and, where the
candidates are not collinear, a motion direction and a speed, at the cost of one register read per neighbour. On
Mackey-Glass the measured mechanism is the delay line and the ensemble of noisy streams, not the lag clocks, which stayed
near zero.

On DVS128 Gesture the temporal readouts alone achieved 98.03\% on new users, and the
average with the spatial readouts lost 1.4 points on the test users while it had gained 0.9 in cross-validation. The test
for the next read is a temporal readout of the race maps, selected by the same cross-validation over whole users, against
\dvstopname's \dvstop\%.

On cost, the keyword model holds 2.5 times less state than M5 and does 5.4 times its multiply-adds per clip in the
harness's count, plus its race arithmetic; the
primate-reaching ensemble holds less state than bigRSNN and does about 24 times its operations, in multiply-adds rather
than accumulates (our counts under NeuroBench's definitions); the later single model does fewer operations per bin than
bigRSNN (35,647 against 42,004, most of ours multiply-adds and all of bigRSNN's accumulates; our counts under
NeuroBench's definitions) and holds a third of its state. These counts
are dense where noted; on event-driven hardware, counters, input channels and bands that receive no event do no work.

\section*{Code and data}
Code and configurations: \codeurl. Data: the NeuroBench MSWC subset (CC BY 4.0, Hugging Face
\texttt{NeuroBench/mswc\_fscil\_subset}); the primate reaching recordings~\citep{odoherty2017reaching} (CC BY 4.0, Zenodo
583331); the NeuroBench Mackey-Glass series~\citep{mackey1977oscillation}; THU-EACT-50-CHL~\citep{gao2023thueact} (MIT
licence); DVS128 Gesture~\citep{amir2017gesture}.

\section*{Use of AI assistance}
The research was carried out with extensive use of AI coding agents built on large language models. The agents were used
for implementation, experiment execution, analysis and drafting. Every result number is taken from the saved records of
the registered reads, and the figures are drawn from them by script; published values are from the cited papers, the
NeuroBench leaderboard and repository. The author takes full responsibility for the content. No language model is part
of the method.

\bibliographystyle{plainnat}
\bibliography{refs}

\begin{thebibliography}{46}
\providecommand{\natexlab}[1]{#1}
\providecommand{\url}[1]{\texttt{#1}}
\expandafter\ifx\csname urlstyle\endcsname\relax
  \providecommand{\doi}[1]{doi: #1}\else
  \providecommand{\doi}{doi: \begingroup \urlstyle{rm}\Url}\fi

\bibitem[Ahmad and Scheinkman(2019)]{ahmad2019dense}
Subutai Ahmad and Luiz Scheinkman.
\newblock How can we be so dense? {The} benefits of using highly sparse
  representations.
\newblock arXiv:1903.11257, 2019.

\bibitem[Amir et~al.(2017)Amir, Taba, Berg, Melano, McKinstry, Di~Nolfo, Nayak,
  Andreopoulos, Garreau, Mendoza, et~al.]{amir2017gesture}
Arnon Amir, Brian Taba, David Berg, Timothy Melano, Jeffrey McKinstry, Carmelo
  Di~Nolfo, Tapan Nayak, Alexander Andreopoulos, Guillaume Garreau, Marcela
  Mendoza, et~al.
\newblock A low power, fully event-based gesture recognition system.
\newblock In \emph{IEEE Conference on Computer Vision and Pattern Recognition
  (CVPR)}, pages 7388--7397, 2017.
\newblock \doi{10.1109/CVPR.2017.781}.

\bibitem[Ancilotto et~al.(2026)Ancilotto, Amprimo, Di~Carlo, and
  Farella]{ancilotto2026nestformer}
Alberto Ancilotto, Gianluca Amprimo, Stefano Di~Carlo, and Elisabetta Farella.
\newblock Elastic spiking transformers for efficient gesture understanding.
\newblock arXiv:2605.13869, 2026.

\bibitem[Anonymous(2026)]{anon2026eventvista}
Anonymous.
\newblock Preserve broadly, observe adaptively: Budget-decoupled event-point
  learning for action recognition.
\newblock ICLR 2027 conference submission 6728, OpenReview forum UcGYa2HG06,
  2026.

\bibitem[Benosman et~al.(2014)Benosman, Clercq, Lagorce, Ieng, and
  Bartolozzi]{benosman2014flow}
Ryad Benosman, Charles Clercq, Xavier Lagorce, Sio-Hoi Ieng, and Chiara
  Bartolozzi.
\newblock Event-based visual flow.
\newblock \emph{IEEE Transactions on Neural Networks and Learning Systems},
  25\penalty0 (2):\penalty0 407--417, 2014.
\newblock \doi{10.1109/TNNLS.2013.2273537}.

\bibitem[Chen et~al.(2024)Chen, Yang, Deng, Teng, and Pan]{chen2024spikmamba}
Jiaqi Chen, Yan Yang, Shizhuo Deng, Da~Teng, and Liyuan Pan.
\newblock {SpikMamba}: When {SNN} meets {Mamba} in event-based human action
  recognition.
\newblock In \emph{ACM Multimedia Asia}, 2024.
\newblock arXiv:2410.16746.

\bibitem[Ellenberger et~al.(2026)Ellenberger, Haider, Jordan, Max, Jaras,
  Kriener, Benitez, and Petrovici]{ellenberger2026gle}
Benjamin Ellenberger, Paul Haider, Jakob Jordan, Kevin Max, Ismael Jaras, Laura
  Kriener, Federico Benitez, and Mihai~A. Petrovici.
\newblock Backpropagation through space, time, and the brain.
\newblock \emph{Nature Communications}, 17:\penalty0 66, 2026.
\newblock arXiv:2403.16933.

\bibitem[Fan and Hao(2026)]{fan2026smvear}
Rui Fan and Weidong Hao.
\newblock {SMV-EAR}: Bring spatiotemporal multi-view representation learning
  into efficient event-based action recognition.
\newblock In \emph{IEEE/CVF Conference on Computer Vision and Pattern
  Recognition (CVPR)}, 2026.
\newblock arXiv:2601.17391.

\bibitem[Fang et~al.(2021)Fang, Yu, Chen, Masquelier, Huang, and
  Tian]{fang2021plif}
Wei Fang, Zhaofei Yu, Yanqi Chen, Timoth{\'e}e Masquelier, Tiejun Huang, and
  Yonghong Tian.
\newblock Incorporating learnable membrane time constant to enhance learning of
  spiking neural networks.
\newblock In \emph{IEEE/CVF International Conference on Computer Vision
  (ICCV)}, 2021.

\bibitem[Feng et~al.(2026{\natexlab{a}})Feng, Wang, Zhan, Huang, Zhang, and
  Li]{feng2026svgmamba}
Weibin Feng, Xiaoping Wang, Xin Zhan, Hongzhi Huang, Siyuan Zhang, and Jiang
  Li.
\newblock {SVG-Mamba}: An efficient local-to-global sparse voxel graph mamba
  for event stream recognition.
\newblock \emph{Knowledge-Based Systems}, 352:\penalty0 117117,
  2026{\natexlab{a}}.
\newblock \doi{10.1016/j.knosys.2026.117117}.

\bibitem[Feng et~al.(2026{\natexlab{b}})Feng, Wang, Zhang, Zhan, Huang, and
  Li]{feng2026agfinet}
Weibin Feng, Xiaoping Wang, Siyuan Zhang, Xin Zhan, Hongzhi Huang, and Jiang
  Li.
\newblock {AGFI-Net}: Adaptive graph feature interaction network for
  event-based motion recognition and detection.
\newblock \emph{IEEE Transactions on Circuits and Systems for Video
  Technology}, 36:\penalty0 18314--18328, 2026{\natexlab{b}}.
\newblock \doi{10.1109/TCSVT.2026.3727891}.
\newblock Early access 26 August 2026; THU-EACT-50-CHL and DVS128 Gesture
  values as printed in the figure of
  \url{https://github.com/hust-fstudy/AGFI-Net}.

\bibitem[Funakoshi(2026)]{neurobench2026issue278}
Makoto Funakoshi.
\newblock {Mackey-Glass Chaotic Function Prediction} submission candidate.
\newblock NeuroBench repository, issue 278,
  \url{https://github.com/NeuroBench/neurobench/issues/278}, 2026.
\newblock Opened 20 September 2026.

\bibitem[Gao et~al.(2023)Gao, Lu, Li, Ma, Du, Li, and Dai]{gao2023thueact}
Yue Gao, Jiaxuan Lu, Siqi Li, Nan Ma, Shaoyi Du, Yipeng Li, and Qionghai Dai.
\newblock Action recognition and benchmark using event cameras.
\newblock \emph{IEEE Transactions on Pattern Analysis and Machine
  Intelligence}, 45\penalty0 (12):\penalty0 14081--14097, 2023.
\newblock \doi{10.1109/TPAMI.2023.3300741}.

\bibitem[Hao(2026)]{hao2026holoev}
Weidong Hao.
\newblock {HoloEv-Net}: Efficient event-based action recognition via
  holographic spatial embedding and global spectral gating.
\newblock In \emph{International Joint Conference on Neural Networks (IJCNN)},
  2026.
\newblock arXiv:2602.04182.

\bibitem[Katti et~al.(2026)Katti, Selvakumar, Chaudhari, and
  Jariwala]{katti2026ferronds}
Keshava Katti, Adithya Selvakumar, Pratik Chaudhari, and Deep Jariwala.
\newblock Neural dynamical systems on ferroelectric compute-in-memory for
  real-time forecasting.
\newblock \emph{Neuromorphic Computing and Engineering}, 6:\penalty0 044003,
  2026.
\newblock \doi{10.1088/2634-4386/aeac81}.

\bibitem[Keime et~al.(2026)Keime, Cuperlier, and Cottereau]{keime2026react}
Geoffroy Keime, Nicolas Cuperlier, and Benoit~R. Cottereau.
\newblock {REACT}: A fully spiking state-space model for real-time event-driven
  temporal perception.
\newblock arXiv:2609.19204, 2026.

\bibitem[Keski-Valkama(2026)]{keskivalkama2026clockrace}
Tero Keski-Valkama.
\newblock {ClockRace}: Temporal graph prediction from addressed time-referenced
  records.
\newblock arXiv:2611.35910, 2026.

\bibitem[Krausse et~al.(2025)Krausse, Vasilache, Knobloch, and
  Becker]{krausse2025realtime}
Jann Krausse, Alexandru Vasilache, Klaus Knobloch, and Juergen Becker.
\newblock Realtime-capable hybrid spiking neural networks for neural decoding
  of cortical activity.
\newblock In \emph{Neuro Inspired Computational Elements Conference (NICE)},
  2025.
\newblock arXiv:2506.13400.

\bibitem[Kugele et~al.(2020)Kugele, Pfeil, Pfeiffer, and
  Chicca]{kugele2020efficient}
Alexander Kugele, Thomas Pfeil, Michael Pfeiffer, and Elisabetta Chicca.
\newblock Efficient processing of spatio-temporal data streams with spiking
  neural networks.
\newblock \emph{Frontiers in Neuroscience}, 14:\penalty0 439, 2020.
\newblock \doi{10.3389/fnins.2020.00439}.

\bibitem[Lagorce et~al.(2017)Lagorce, Orchard, Galluppi, Shi, and
  Benosman]{lagorce2017hots}
Xavier Lagorce, Garrick Orchard, Francesco Galluppi, Bertram~E. Shi, and
  Ryad~B. Benosman.
\newblock {HOTS}: A hierarchy of event-based time-surfaces for pattern
  recognition.
\newblock \emph{IEEE Transactions on Pattern Analysis and Machine
  Intelligence}, 39\penalty0 (7):\penalty0 1346--1359, 2017.
\newblock \doi{10.1109/TPAMI.2016.2574707}.

\bibitem[Liu et~al.(2024)Liu, Gygax, Rossbroich, Chua, Zhang, and
  Zenke]{liu2024rsnn}
Tengjun Liu, Julia Gygax, Julian Rossbroich, Yansong Chua, Shaomin Zhang, and
  Friedemann Zenke.
\newblock Decoding finger velocity from cortical spike trains with recurrent
  spiking neural networks.
\newblock In \emph{IEEE Biomedical Circuits and Systems Conference (BioCAS)},
  2024.
\newblock arXiv:2409.01762.

\bibitem[Mackey and Glass(1977)]{mackey1977oscillation}
Michael~C. Mackey and Leon Glass.
\newblock Oscillation and chaos in physiological control systems.
\newblock \emph{Science}, 197\penalty0 (4300):\penalty0 287--289, 1977.
\newblock \doi{10.1126/science.267326}.

\bibitem[Mazumder et~al.(2021)Mazumder, Chitlangia, Banbury, Kang, Ciro,
  Achorn, Galvez, Sabini, Mattson, Kanter, Diamos, Warden, Meyer, and
  Reddi]{mazumder2021mswc}
Mark Mazumder, Sharad Chitlangia, Colby Banbury, Yiping Kang, Juan~Manuel Ciro,
  Keith Achorn, Daniel Galvez, Mark Sabini, Peter Mattson, David Kanter, Greg
  Diamos, Pete Warden, Josh Meyer, and Vijay~Janapa Reddi.
\newblock Multilingual spoken words corpus.
\newblock In \emph{Advances in Neural Information Processing Systems, Datasets
  and Benchmarks Track}, 2021.

\bibitem[Norrby et~al.(2026)Norrby, Wilkinson, Nyblom, and
  Gustafsson]{norrby2026cstr}
Emma Norrby, Tomas Wilkinson, Per Nyblom, and David Gustafsson.
\newblock Event-based action recognition by pre-training on multi-frame
  representations.
\newblock arXiv:2610.13856, 2026.

\bibitem[O'Doherty et~al.(2017)O'Doherty, Cardoso, Makin, and
  Sabes]{odoherty2017reaching}
Joseph~E. O'Doherty, Mariana M.~B. Cardoso, Joseph~G. Makin, and Philip~N.
  Sabes.
\newblock Nonhuman primate reaching with multichannel sensorimotor cortex
  electrophysiology.
\newblock Zenodo, 2017.

\bibitem[Press et~al.(2022)Press, Smith, and Lewis]{press2022alibi}
Ofir Press, Noah~A. Smith, and Mike Lewis.
\newblock Train short, test long: Attention with linear biases enables input
  length extrapolation.
\newblock In \emph{International Conference on Learning Representations}, 2022.

\bibitem[Raffel et~al.(2020)Raffel, Shazeer, Roberts, Lee, Narang, Matena,
  Zhou, Li, and Liu]{raffel2020t5}
Colin Raffel, Noam Shazeer, Adam Roberts, Katherine Lee, Sharan Narang, Michael
  Matena, Yanqi Zhou, Wei Li, and Peter~J. Liu.
\newblock Exploring the limits of transfer learning with a unified text-to-text
  transformer.
\newblock \emph{Journal of Machine Learning Research}, 21\penalty0
  (140):\penalty0 1--67, 2020.

\bibitem[{saa938}(2026{\natexlab{a}})]{neurobench2026pr283}
{saa938}.
\newblock Add a {Mackey--Glass} delay model with observed training history.
\newblock NeuroBench repository, pull request 283,
  \url{https://github.com/NeuroBench/neurobench/pull/283}, 2026{\natexlab{a}}.
\newblock Opened 9 December 2026; GitHub user saa938.

\bibitem[{saa938}(2026{\natexlab{b}})]{neurobench2026pr284}
{saa938}.
\newblock Add learned {Gaussian} kernel benchmark for {Mackey--Glass}.
\newblock NeuroBench repository, pull request 284,
  \url{https://github.com/NeuroBench/neurobench/pull/284}, 2026{\natexlab{b}}.
\newblock Opened 15 December 2026. Code and per-window scores at revision
  d08b9247.

\bibitem[Sun et~al.(2025)Sun, Wu, Devos, and Botteldooren]{sun2025pfasnn}
Pengfei Sun, Jibin Wu, Paul Devos, and Dick Botteldooren.
\newblock Towards parameter-free attentional spiking neural networks.
\newblock \emph{Neural Networks}, 185:\penalty0 107154, 2025.
\newblock \doi{10.1016/j.neunet.2025.107154}.

\bibitem[{tunadeniz1304}(2026)]{neurobench2026pr279}
{tunadeniz1304}.
\newblock Add {Keyword FSCIL} leaderboard entry: {SNN-CL2N} ({SNN} with integer
  three-factor prototype learning).
\newblock NeuroBench repository, pull request 279,
  \url{https://github.com/NeuroBench/neurobench/pull/279}, 2026.
\newblock Opened 1 October 2026, merged into the dev branch 2 November 2026;
  GitHub user tunadeniz1304.

\bibitem[Vasilache et~al.(2024)Vasilache, Krausse, Knobloch, and
  Becker]{vasilache2024hybrid}
Alexandru Vasilache, Jann Krausse, Klaus Knobloch, and Juergen Becker.
\newblock Hybrid spiking neural networks for low-power intra-cortical
  brain-machine interfaces.
\newblock In \emph{IEEE Biomedical Circuits and Systems Conference (BioCAS)},
  2024.
\newblock arXiv:2409.04428.

\bibitem[Vaswani et~al.(2017)Vaswani, Shazeer, Parmar, Uszkoreit, Jones, Gomez,
  Kaiser, and Polosukhin]{vaswani2017attention}
Ashish Vaswani, Noam Shazeer, Niki Parmar, Jakob Uszkoreit, Llion Jones,
  Aidan~N. Gomez, {\L}ukasz Kaiser, and Illia Polosukhin.
\newblock Attention is all you need.
\newblock In \emph{Advances in Neural Information Processing Systems}, 2017.

\bibitem[Wang et~al.(2019)Wang, Chao, Weinberger, and van~der
  Maaten]{wang2019simpleshot}
Yan Wang, Wei-Lun Chao, Kilian~Q. Weinberger, and Laurens van~der Maaten.
\newblock {SimpleShot}: Revisiting nearest-neighbor classification for few-shot
  learning.
\newblock arXiv:1911.04623, 2019.

\bibitem[Wang et~al.(2024)Wang, Wang, and Liu]{wang2024aegru}
Yuanxi Wang, Zuowen Wang, and Shih-Chii Liu.
\newblock Leveraging recurrent neural networks for predicting motor movements
  from primate motor cortex neural recordings.
\newblock In \emph{IEEE Biomedical Circuits and Systems Conference (BioCAS)},
  2024.
\newblock arXiv:2410.22283.

\bibitem[Wu and Abhayaratne(2026)]{wu2026cgssn}
Lihui Wu and Charith Abhayaratne.
\newblock {CGSSN}: A coupled graph spiking skeleton network for human action
  recognition using neuromorphic vision sensors.
\newblock In \emph{International Joint Conference on Neural Networks (IJCNN)},
  pages 1--8, 2026.
\newblock \doi{10.1109/IJCNN69854.2026.11729111}.

\bibitem[Wu et~al.(2020)Wu, Zhang, Lin, Li, Wang, and Tang]{wu2020liafnet}
Zhenzhi Wu, Hehui Zhang, Yihan Lin, Guoqi Li, Meng Wang, and Ye~Tang.
\newblock {LIAF-Net}: Leaky integrate and analog fire network for lightweight
  and efficient spatiotemporal information processing.
\newblock arXiv:2011.06176, 2020.

\bibitem[Yellott(1977)]{yellott1977luce}
John~I. Yellott.
\newblock The relationship between {Luce's} choice axiom, {Thurstone's} theory
  of comparative judgment, and the double exponential distribution.
\newblock \emph{Journal of Mathematical Psychology}, 15:\penalty0 109--144,
  1977.
\newblock \doi{10.1016/0022-2496(77)90026-8}.

\bibitem[Yik et~al.(2025)Yik, Van~den Berghe, den Blanken, Bouhadjar, Fabre,
  Hueber, Ke, Khoei, Kleyko, Pacik-Nelson, et~al.]{yik2025neurobench}
Jason Yik, Korneel Van~den Berghe, Douwe den Blanken, Younes Bouhadjar, Maxime
  Fabre, Paul Hueber, Weijie Ke, Mina~A. Khoei, Denis Kleyko, Noah
  Pacik-Nelson, et~al.
\newblock The {NeuroBench} framework for benchmarking neuromorphic computing
  algorithms and systems.
\newblock \emph{Nature Communications}, 16:\penalty0 1545, 2025.
\newblock \doi{10.1038/s41467-025-56739-4}.

\bibitem[Yoo et~al.(2023)Yoo, Lee, Wang, Wang, and Lu]{yoo2023rnnet}
Sangmin Yoo, Eric Yeu-Jer Lee, Ziyu Wang, Xinxin Wang, and Wei~D. Lu.
\newblock {RN-Net}: Reservoir nodes-enabled neuromorphic vision sensing
  network.
\newblock arXiv:2303.10770, 2023.

\bibitem[Yu et~al.(2022)Yu, Gu, Li, Wang, Wang, and Li]{yu2022stsc}
Chengting Yu, Zheming Gu, Da~Li, Gaoang Wang, Aili Wang, and Erping Li.
\newblock {STSC-SNN}: Spatio-temporal synaptic connection with temporal
  convolution and attention for spiking neural networks.
\newblock \emph{Frontiers in Neuroscience}, 16, 2022.

\bibitem[Zhang et~al.(2025)Zhang, Yu, Zhong, Wang, Xu, and
  Zhang]{zhang2025staa}
Tianqing Zhang, Kairong Yu, Xian Zhong, Hongwei Wang, Qi~Xu, and Qiang Zhang.
\newblock {STAA-SNN}: Spatial-temporal attention aggregator for spiking neural
  networks.
\newblock In \emph{IEEE/CVF Conference on Computer Vision and Pattern
  Recognition (CVPR)}, 2025.

\bibitem[Zheng et~al.(2021)Zheng, Wu, Deng, Hu, and Li]{zheng2021tdbn}
Hanle Zheng, Yujie Wu, Lei Deng, Yifan Hu, and Guoqi Li.
\newblock Going deeper with directly-trained larger spiking neural networks.
\newblock In \emph{AAAI Conference on Artificial Intelligence}, volume~35,
  pages 11062--11070, 2021.
\newblock \doi{10.1609/aaai.v35i12.17320}.

\bibitem[Zhou et~al.(2022)Zhou, Wang, Ye, Ma, Pu, and Zhan]{zhou2022fact}
Da-Wei Zhou, Fu-Yun Wang, Han-Jia Ye, Liang Ma, Shiliang Pu, and De-Chuan Zhan.
\newblock Forward compatible few-shot class-incremental learning.
\newblock In \emph{IEEE/CVF Conference on Computer Vision and Pattern
  Recognition (CVPR)}, 2022.

\bibitem[Zhou et~al.(2024)Zhou, Zheng, Lyu, and Wang]{zhou2024exact}
Jiazhou Zhou, Xu~Zheng, Yuanhuiyi Lyu, and Lin Wang.
\newblock {ExACT}: Language-guided conceptual reasoning and uncertainty
  estimation for event-based action recognition and more.
\newblock In \emph{IEEE/CVF Conference on Computer Vision and Pattern
  Recognition (CVPR)}, 2024.
\newblock arXiv:2403.12534.

\bibitem[Zhou et~al.(2023)Zhou, Zhu, He, Wang, Yan, Tian, and
  Yuan]{zhou2023spikformer}
Zhaokun Zhou, Yuesheng Zhu, Chao He, Yaowei Wang, Shuicheng Yan, Yonghong Tian,
  and Li~Yuan.
\newblock Spikformer: When spiking neural network meets transformer.
\newblock In \emph{International Conference on Learning Representations}, 2023.

\end{thebibliography}

\end{document}